\documentclass[letterpaper, 10 pt, conference]{ieeeconf}

\newif\ifnewmodelversion
\newmodelversiontrue
\IEEEoverridecommandlockouts
\usepackage{amsmath}
\usepackage{amssymb}
\usepackage[final]{graphicx}
\usepackage[percent]{overpic}
\usepackage{bm}
\usepackage{cite}
\usepackage[tracking]{microtype}
\usepackage{csquotes}
\usepackage{mathtools}
\usepackage[shortcuts, acronym, toc, nonumberlist=false]{glossaries}

\newcommand{\etal}{et al.\ }
\newcommand{\ie}{i.\,e.}
\newcommand{\eg}{e.\,g.}
\newcommand{\wrt}{w.\,r.\,t.\ }

\usepackage{booktabs}
\usepackage{boldline}
\usepackage{siunitx}
\DeclarePairedDelimiter\abs{\lvert}{\rvert}%
\DeclareSIUnit{\rad}{rad}
\newacronym{marl}  {MARL}   {Multi-Agent Reinforcement Learning}
\newacronym{sarl}  {SARL}   {Single-Agent Reinforcement Learning}
\newacronym{pomg}  {POMG}   {Partially-Observable Markov Game}
\newacronym{pomdp} {POMDP}  {Partially-Observable Markov Decision Process}
\newacronym{ne}    {NE}     {Nash Equilibrium}
\newacronym{rl}    {RL}     {Reinforcement Learning}
\newacronym{sac}   {SAC}    {Soft Actor Critic}
\newacronym{ppo}   {PPO}    {Proximal Policy Optimization}
\newacronym{bc}    {BC}     {Behavior Cloning}
\newacronym{mlp}   {MLP}    {multi-layer perceptron}
\newacronym{gae}   {GAE}    {Generalized Advantage Estimation}
\newacronym{ps}    {PS}     {Parameter Sharing}

\title{\LARGE \bf
Modeling Interaction-Aware Driving Behavior using Graph-Based Representations and Multi-Agent Reinforcement Learning
}
\author{Fabian Konstantinidis$^{1}$,
        Moritz Sackmann$^{1}$,
        Ulrich Hofmann$^{1}$, and
        Christoph Stiller$^{2}$
\thanks{This work is a result of the joint research project STADT:up (19A22006E). The project is supported by the German Federal Ministry for Economic Affairs and Climate Action (BMWK), based on a decision of the German Bundestag. The author is solely responsible for the content of this publication.}
\thanks{$^{1}$Pre-Development of Automated Driving, CARIAD SE, 38440 Wolfsburg, Germany. Email:
        {\tt\small \{fabian.konstantinidis, moritz.sackmann, ulrich.hofmann\}@cariad.technology}}
\thanks{$^{2}$Institute of Measurement and Control Systems, Karlsruhe Institute of Technology (KIT), 76131 Karlsruhe, Germany.
Email: {\tt\small stiller@kit.edu}
}
}

\begin{document}

\maketitle
\thispagestyle{empty}
\pagestyle{empty}

\begin{abstract}
Modeling the driving behavior of traffic participants in highly interactive traffic situations, such as roundabouts, poses a significant challenge due to the complex interactions and the variety of traffic situations. To address this task, we propose a combination of graph-based representations of the environment with \gls{marl}. By utilizing a graph-based representation of the local environment of each vehicle, our approach efficiently accounts for road structures and a varying number of surrounding vehicles interacting with each other. Building upon this representation, \gls{marl} enables us to learn a driving policy based on a minimal set of principles: drivers want to move along the road while avoiding collisions and maintaining comfortable accelerations. Sharing the learned policy among all agents allows us to leverage \gls{ppo}, a policy gradient \gls{rl} algorithm. To evaluate our proposed model, we conduct experiments in a roundabout scenario from the INTERACTION dataset and compare it to a model learned via \gls{bc}. The results demonstrate that our proposed model is capable of maneuvering through dense traffic, indicating that our graph-based representation is well suitable for modeling and understanding complex road layouts and interactions between agents.
\end{abstract}

\section{INTRODUCTION} \label{sec:intro}
Modeling the behavior of traffic participants is a key component in the development of automated vehicles. The most prominent applications are the prediction of other vehicles' reactions to the own behavior in interactive motion planning, such as  \cite{Hubmann18}, and the simulation of other vehicles for closed-loop validation of driving functions, \eg, \cite{Carla17}. This work focuses on obtaining a driver model that is able to maneuver through dense traffic and utilizes a general representation of its local environment.

A straightforward approach to obtaining a behavior model is to manually specify the actions the model should take based on predetermined conditions, \eg, \cite{Kestin07, Kesting10}. However, this approach has several drawbacks. It can be challenging to represent the complex decision-making process of a human driver using a large number of conditions. Additionally, these models are often inflexible and struggle to adapt to novel situations, limiting their usefulness to only simple traffic scenarios, such as lane keeping.

\begin{figure}[t]
  \centering
  \includegraphics[width=0.47\textwidth]{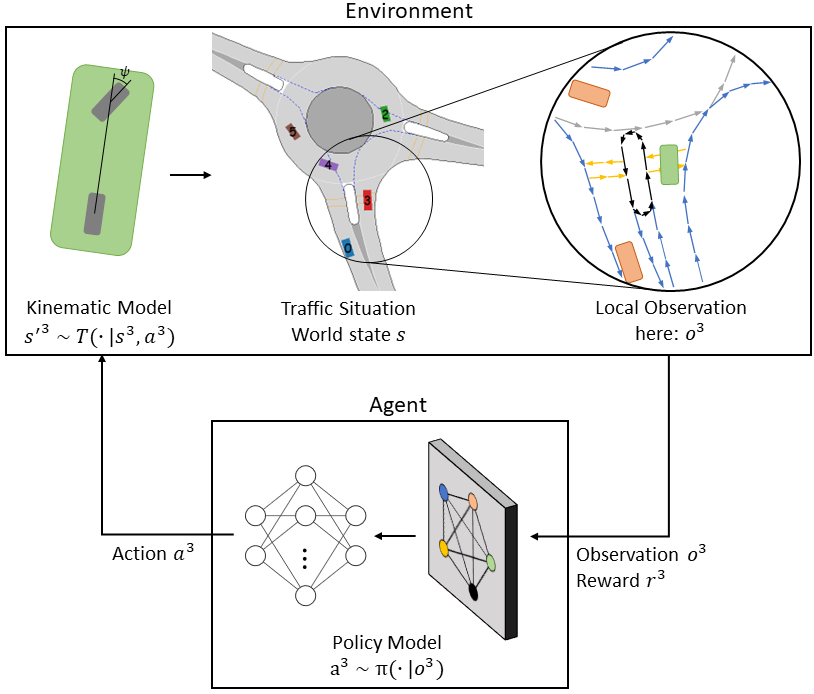}
  \caption{Simulation setup:
  The agent number $3$ receives a noisy observation from the environment describing the traffic situation from the agent's point of view. It then selects an adequate action according to its policy model, which is executed via the kinematic bicycle model \cite{Kong15}. The same procedure is simultaneously executed for each vehicle in the situation, resulting in the updated world state.
  }
  \label{fig:simulator}
\end{figure}

When dealing with complex traffic situations, learning-based models are often used to directly map observations to executed actions. Many works employ \gls{bc} for learning a driver model, \eg, \cite{Lenz17, Morton16}. In \gls{bc}, a dataset of observation-action pairs demonstrated by experts is used to train a model that predicts the action given the corresponding observation. This data-driven approach effectively captures non-linear dependencies in the input features. Nevertheless, the model only yields reasonable actions for observations similar to those used for training. Since the model is used inside a simulation loop, as depicted in Figure \ref{fig:simulator}, errors can accumulate, and the model may encounter states that it has not seen during training. This phenomenon is known as \enquote{covariate shift} \cite{Spencer21}.

As an alternative to \gls{bc}, we specify a simple reward function that describes desirable behavior, such as maintaining a target speed while keeping longitudinal and lateral accelerations low and avoiding collisions with other vehicles. To derive a policy that maximizes the specified reward, \gls{rl} methods are used, \eg, \cite{Sackmann22}. The core idea of \gls{rl} is to try different actions in a simulated environment and then update a policy network to prioritize actions that lead to higher rewards.

However, when learning a driver model in a simulated environment, a paradoxical dilemma is faced, as a model of the other agents is required to learn a policy that interacts with them. To alleviate this issue, we build upon the results of our prior work \cite{Konstantinidis21} and frame the problem as a multi-agent learning task with homogeneous agents, which allows us to apply the concept of \gls{ps} \cite{Gupta17}. In \gls{ps}, each agent is controlled by a copy of the same shared policy that maps local observations to actions. The training of the policy is performed based on the collected experiences of all agents.

The model needs to perceive and understand its local environment to produce reasonable actions. Many existing works use a set of manually defined features to describe the agent's local environment, \eg, \cite{Schulz19, Sackmann22}. Feature vectors are especially appealing because they are computationally efficient and represent information in a concise numerical format, where each feature has a clear meaning. Thus, the data presented to the model can precisely be controlled and interpreted. However, it is challenging to design a set of features that adequately captures the entire spectrum of traffic situations. Furthermore, feature vectors have a fixed size and ordering, which limits the number of surrounding agents that can be considered and requires a specific feature arrangement.

Addressing the limitations of feature vectors, many works employ image-based representations of an agent's environment, \eg, \cite{Gilles21, Kendall19}. Image-based representations offer an enhanced generalization in representing complex traffic scenarios and can jointly account for the ego vehicle and both the static and dynamic elements of its environment. Unlike feature vectors, there is no need to manually define or precompute specific features to describe the scene. However, processing entire images is computationally more demanding than working with feature vectors, and some information can be lost in the rasterization process. Additionally, much irrelevant information might be included in the image, thus increasing the computational complexity of models.

Instead, we use a graph-based representation to describe the agent's environment. This enables us to combine the expressiveness and compactness of feature vectors with the flexibility of image-based representations. In a graph, agents and the static environment are represented as a set of nodes that are connected via edges, thus capturing spatial relationships well. The interactions between nodes need not be explicitly defined, but can easily be modeled by a learnable message-passing mechanism. In a graph, latent information is exchanged between connected nodes, making it especially suitable for modeling complex interactions between agents.

\textbf{\emph{Contributions}}:
In this work, we propose combining \gls{ps}-\gls{marl} with graph-based representations of the agent's local environment to learn driver models capable of navigating through dense traffic. The proposed graph-based observation allows the agent to flexibly account for different road structures as well as a variable number of surrounding agents interacting with each other. We evaluate the proposed approach using the publicly available INTERACTION dataset \cite{Zhan19}. To the best of our knowledge, this is the first work that combines \gls{marl} with graph-based observations for learning behavior models in urban traffic scenarios.

\section{Related Work} \label{sec:related}

Learning driver models through interactions is especially appealing as it does not require a dataset of expert demonstrations. Consequently, several existing works have utilized \gls{rl} methods for this task, \eg, \cite{Kendall19, Bouton20, Sackmann22}. Bouton \etal \cite{Bouton20} incorporate previous copies of the learned policy to control other vehicles during training. That way interactions are effectively captured and the task is framed as a multi-agent learning task. In our previous work \cite{Konstantinidis21}, we go one step further and control each agent with a copy of the same policy, thus enabling a centralized training curriculum.

Many works that employ graph-based representations of the agent's environment are based on the ideas presented in \cite{Liang20} and \cite{Gao20}, \eg, \cite{Gilles22, Zhao21, Gu21, Zeng21}.

In \cite{Liang20}, LaneGCN is proposed, where the road network is modeled as a directed graph connecting different lane nodes. Each lane node describes two consecutive points along the center of the lane. Dilated graph convolutions expand the receptive field, while an attention operation captures agent-environment interactions. To obtain a more generalized representation that efficiently distributes information throughout the graph while still utilizing the connectivity of roads, Gilles \etal \cite{Gilles22} adopt the concepts introduced in \cite{Liang20} and apply them to lanelets \cite{Poggenhans18} instead of individual lane nodes.

Alternatively, VectorNet \cite{Gao20} employs a different approach by representing the previous trajectories of agents and map features, such as lane markings or boundaries, as sequences of vectors. Vectors of the same polyline are grouped and passed to a subgraph network to generate polyline-level features. Interactions between polylines are captured using a fully connected global graph. The same approach is used in \cite{Zhao21} and \cite{Gu21} to score sampled target positions along the road.

The novelty of our approach lies in the combination of the two methods: The discussed either use a graph-based representation for supervised trajectory prediction, or use a feature-vector-based representation in \gls{marl} training.

A first step in this direction is presented in \cite{Diehl21}, where \gls{sarl} is combined with a graph-based representation. In this setup, the learned policy exclusively controls the ego vehicle, while the surrounding agents are controlled by rule-based models using the CARLA simulator \cite{Carla17}. The environment of the ego is encoded using a VectorNet backbone, utilizing polylines sampled along the center of the lane to represent the static environment.

We argue that utilizing \gls{sarl} in a simulated environment, where the surrounding agents are controlled by rule-based models, is ill-suited for obtaining a driver model, as rule-based models often struggle to capture complex interactions \cite{Rock22}. Furthermore, the center of the road is not suitable for representing the static environment, as there are situations where it cannot be determined exactly, \eg, because of missing road markings on one side. Additionally, valuable information is lost in this representation, \eg, pedestrian crossings or different types of road markings.

Instead, we represent the static environment by approximating road markings as polylines. Furthermore, we initialize traffic situations using data recorded in real traffic and learn an interaction-aware behavior model using \gls{ps}-\gls{marl}.

\section{TECHNICAL BACKGROUND}

\subsection{Behavior Cloning}
\gls{bc} is an appealing approach to learning behavior models in a straightforward and data-efficient manner, while exclusively leveraging real data. Hence, in this work, we use it as a baseline for our proposed model. \gls{bc} is a supervised learning method that tries to imitate human demonstrations given as a dataset $D = \{(o_1, a_1), (o_2, a_2), \dots \}$ of observations $o$ and corresponding actions $a$ by learning the parameters $\theta$ of a policy $\pi_\theta$ mapping observations to actions. The parameters $\theta$ are learned by minimizing the mean squared error between the predicted action $\hat{a_k} = \pi_\theta(o_k)$ and the corresponding expert's action $a_k$
\begin{equation}
    J_\text{BC}(\pi_\theta) = \frac{1}{n} \sum_{k=1}^n \left( \hat{a_k} - a_k \right)^2.
\end{equation}

\subsection{Reinforcement Learning}
\gls{rl} is an alternative approach to obtaining a driving policy, where an agent tries to learn optimal decisions in an environment through trial-and-error interactions. This sequential decision-making problem is often framed as a \gls{pomdp}: The agent perceives the current state $s \in S$ of the environment in the form of a noisy observation $o \in O$, according to the conditional observation density $\Omega(o \mid s)$. It then executes an action $a \in A$, which leads to the environment transitioning to the new state $s' \in S$ according to the conditional transition density $T(s' \mid s, a)$. Finally, the agent receives feedback from the environment in the form of a numerical reward signal $r \in \mathbb{R}$. This iterative process is depicted in Figure \ref{fig:simulator}. A sequence of $H$ state-action pairs is called a trajectory $\tau = (s_0, a_0, s_1, a_1, \dots)$. The goal of the agent is to find the optimal policy $\pi_\theta$ mapping from observations to actions to be taken when making those observations, where $\theta$ denotes the parameters of the policy $\pi$. An optimal policy maximizes its expected return
\begin{equation} \label{eq:rl_objective}
    J(\pi_\theta) = \mathbb{E}_{\tau \sim \pi_\theta} \left[ g(\tau) \right],
\end{equation}
where $g(\tau) = \sum_{i=1}^H \gamma^{i-1} r_{i}$ is the sum of discounted rewards obtained along the trajectory $\tau$. The discount factor $\gamma \in \left[0, 1\right]$ determines the present value of future rewards.

In the case of multiple agents concurrently learning in a shared environment the \gls{pomdp} can be extended to a \gls{pomg} \cite{Lowe17}. In this setting, each agent $n$ can have an individual action space $A^n$, observation space $O^n$, used policy $\pi^n$ as well as reward function $R^n$ used for assigning its numerical rewards. One major challenge of several agents concurrently learning in a shared environment is that each agent is faced with a non-stationary environment, \ie, a transition $o, a^n \rightarrow o'$  from the perspective of agent $n$ might lead to different observations $o'$ at different stages of the learning process because the behavior of the other agents changes during training. To mitigate this issue, we assume the agents to be homogeneous, \ie, the agents share the same action space, observation space, policy and reward function. This allows us to apply the concept of parameter sharing, where a \emph{single} shared policy $\pi$ is trained using the experiences of all agents simultaneously, \ie, $\theta^n = \theta \ \forall n$. Hence, other agents are treated as part of the environment, which enables the use of \gls{sarl} methods for solving the multi-agent problem.

\subsection{Proximal Policy Optimization}
In multi-agent settings, where environment dynamics continuously change, using experiences collected by previous versions of the policy might destabilize the training process \cite{Lowe17}. Hence, compared to our previous work \cite{Konstantinidis21}, we now use \gls{ppo} \cite{Schulman17} to learn the driver model, which is better suited for \gls{marl} than the previously used Soft Actor Critic algorithm \cite{Haarnoja18}. This approach is related to the one presented in \cite{Witt20}, but with the main difference that we assume the agents to be homogeneous, thus enabling a centralized training curriculum.

\gls{ppo} is a model-free on-policy algorithm motivated by the question: how can we make the biggest improvement on a policy using the available data, without changing the policy so much that it causes a significant drop in performance?

Standard policy gradient algorithms, e.g. REINFORCE \cite[Ch.~13]{Sutton18}, maximize (\ref{eq:rl_objective}) by repeatedly estimating the gradient of the trajectory return \wrt the policy parameters via
\begin{equation} \label{eq:objective-function}
    \triangledown_\theta J(\pi_\theta) = \mathbb{E}_{\tau \sim \pi_\theta} \left[ \sum_{t=0}^H \Psi_t \triangledown_\theta \log \pi_\theta \left( a_t \mid o_t \right) \right],
\end{equation}
with $\pi_\theta \left( a_t \mid o_t \right)$ being the probability of taking action $a_t$ when making observation $o_t$ under the stochastic policy $a_t \sim \pi_\theta \left( \cdot \mid o_t \right)$ and $\Psi_t$ being the weights for the gradients $\triangledown_\theta \log \pi_\theta \left( a_t \mid o_t \right)$. A common choice for $\Psi_t$ is the return $g(\tau)$. However, this formulation has several drawbacks: 1) the returns have a large variance; 2) after updating the policy, the previously collected data becomes outdated; 3) large policy update steps can cause the training to collapse.

To reduce the variance in (\ref{eq:objective-function}), an estimate of the advantage $\hat{A}(o_t, a_t) = g(\tau_{t:}) - \hat{V}(o_t)$ is used for $\Psi_t$ in \cite{Schulman17}. Here, $\tau_{t:}$ is the trajectory starting from step $t$ and $\hat{V}(o_t)$ is an estimate of the expected value of an observation, \ie, the expected return, when acting according to the policy after making this observation. Consequently, $\hat{A}(o_t, a_t)$ is only positive for trajectories exceeding the expected return and negative otherwise. Hence, good actions are weighted positively and bad actions negatively, resulting in a more accurate gradient estimate with low variance. The value function is approximated by a separate network, parameterized by $\phi$. This network is trained to predict the return $g(\tau_{t:})$ after making an observation $o_t$.

\ifnewmodelversion
\begin{figure*}[t]
    \centering
    \includegraphics[width=0.8\textwidth]{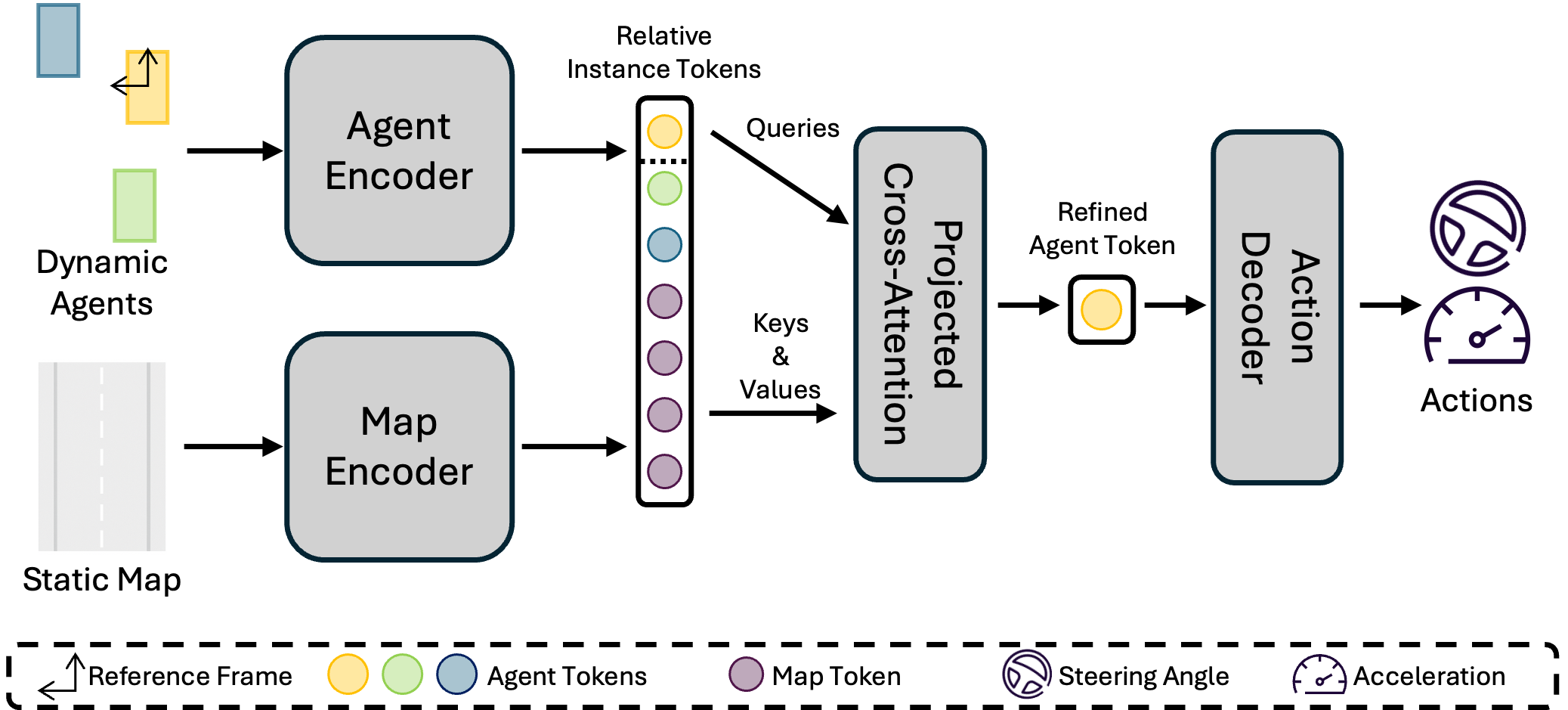}

    \vspace{-0.5ex}
    {\footnotesize (a) Overall policy architecture}

    \vspace{0.75ex}
    \begin{minipage}[t]{0.49\textwidth}
        \centering
        \begin{overpic}[height=0.1\textheight,keepaspectratio]{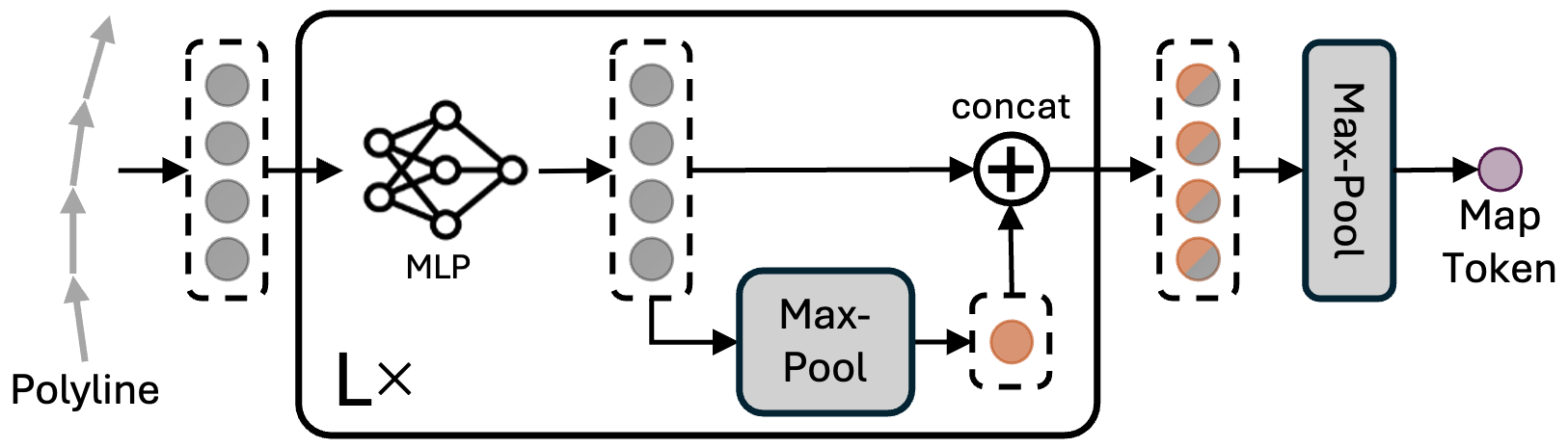}
            \put(20,3){\begingroup\setlength{\fboxsep}{2pt}\colorbox{white}{\small\sffamily 3$\times$}\endgroup}
        \end{overpic}\\[-0.75ex]
        {\footnotesize (b) Map encoder}
    \end{minipage}\hfill
    \begin{minipage}[t]{0.44\textwidth}
        \centering
        \includegraphics[height=0.1\textheight,keepaspectratio]{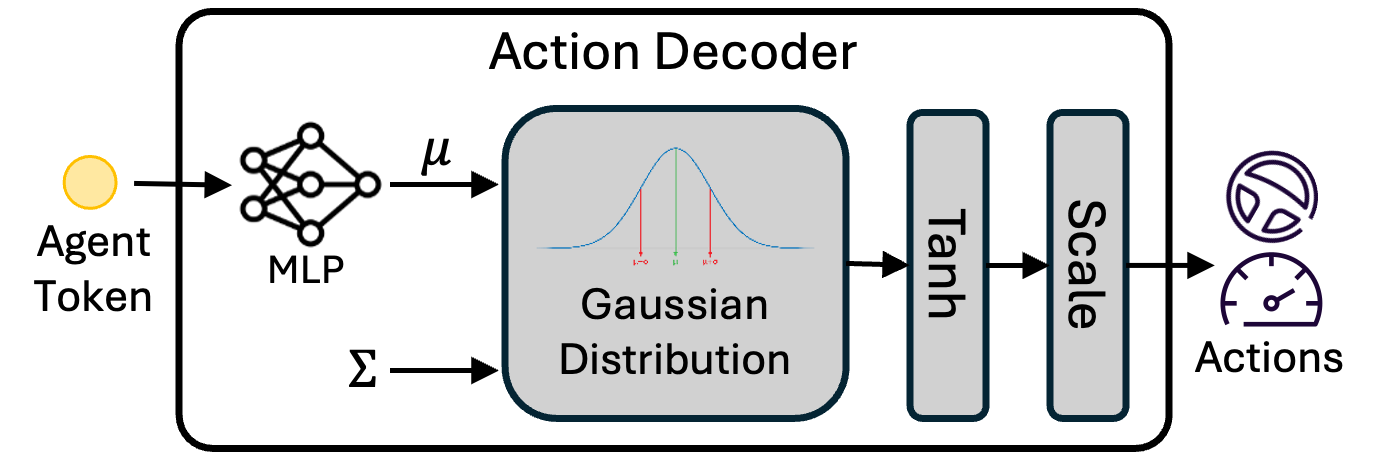}\\[-0.75ex]
        {\footnotesize (c) Action decoder}
    \end{minipage}
    \caption{Proposed behavior model mapping observations to actions. Agent and map encoders embed scene elements into tokens, a projected cross-attention module aggregates information across tokens, and the action decoder outputs the next-step actions.}
    \label{fig:model}
\end{figure*}
\fi

Point 2) indicates that the collected experiences can only be used to make a small step into the direction of the gradient, before the experiences become obsolete. Therefore, in \cite{Schulman17}, importance sampling \cite[Ch.~5.5]{Sutton18} is used to account for the changed policy in the data. Importance sampling is a trick used to approximate actions drawn from an old version of the policy as if they were drawn from the updated policy. This is achieved by weighting the sampled actions according to the likelihood ratio
\begin{equation}
    \eta_t = \frac{\pi_{\theta} (a_t \mid o_t)}{\pi_{\theta_{\mathrm{old}}} (a_t \mid o_t)}.
\end{equation}
This enables to continue using data generated by the old policy for multiple training epochs, improving sample efficiency.

However, with these adaptions, large policy updates are still possible, which might destabilize the training. Thus, in \cite{Schulman17}, it is proposed to clip the likelihood ratio $\eta_t$ to the range $\left[1-\epsilon, 1+\epsilon \right]$ to prevent large policy updates. As a result, the benefit from moving $\eta_t$ outside this interval is removed.

These adaptions result in the new objective
\begin{equation}
\begin{split}
    J_\text{PPO}(\pi_\theta) = \mathbb{E}_{\tau \sim \pi_\theta} \bigr [ \min \bigr ( & \eta_t \hat{A}_t, \\ &\mathrm{clip} \left( \eta_t; 1-\epsilon, 1+\epsilon \right) \hat{A}_t \bigr ) \bigr ],
\end{split}
\end{equation}
where the $\min$ operator causes the resulting objective to be a pessimistic bound of the unclipped objective.

Moreover, we use \gls{gae} to obtain more reliable estimates of the advantage $\hat{A}_t$, introducing the additional hyperparameter $\lambda$ to control the trade-off between variance and bias in the estimates. The idea is described in \cite{Schulman15GAE}.

\section{SYSTEM DESIGN}

\subsection{Action Space} \label{subsec:action_space}
Each agent's motion is controlled by setting two continuous actions: the steering angle $\psi_\mathrm{steer} \in \left[-\pi/6, \pi/6\right]$ and the acceleration $a_\mathrm{ego} \in \left[\SI{-7}{\meter\per\second^2}, \SI{3}{\meter\per\second^2}\right]$. The vehicles are not capable of reversing. Hence, negative accelerations have no effect when $v_\mathrm{ego} = 0$.

\subsection{Model Details}
As stated in section \ref{sec:related}, many existing works employ graph-based observations working with segment-level nodes \cite{Liang20} or polyline-level nodes \cite{Gao20}, whereas the latter is more flexible in handling different sets of input data and generalizes better to complex scenarios. Furthermore, polyline-level nodes can efficiently account for auxiliary information unrelated to the topology of the road graph, \eg, pedestrian crossings or different types of road markings.

Because of these benefits, we use polyline-level nodes to represent the agent's static environment and utilize the VectorNet polyline encoder \cite{Gao20} in both the policy and the value function estimator. Each agent perceives its local environment up to a distance of $30m$ around its current position. To ensure that the observations are invariant to the agent's global position, we translated them into its corresponding reference frame, where the agent is located at the origin and faces in the positive x-direction.

\subsubsection{Policy}
\ifnewmodelversion
Our policy network includes the map encoder from VectorNet \cite{Gao20}, an agent encoder, an interaction module, and a decoder that emits an action (distribution) based on the encoded context. The model is depicted in Figure \ref{fig:model}.
\fi

\ifnewmodelversion
\emph{Map Encoder}:
The first component is the map encoder, which encodes the agent's static environment into latent embeddings of fixed length.
\fi
Each component of the agent's static environment, \eg, road markings or traffic islands, is approximated by a polyline consisting of fixed length vectors, similar to \cite{Gao20}. Thus, the representation $M^n = \{q_j^n\}_{j=1}^Q$ of the static environment around agent $n$ consists of $Q$ polylines, where each polyline $q_j^n = \{\mathbf{v}_{jl}^n \}_{l=1}^L$ consists of $L$ vectors. Each vector is described by a feature vector
\begin{equation}
    \mathbf{v}_{jl}^n = \left[ \mathbf{v}_\mathrm{start}, \mathbf{v}_\mathrm{end}, v_\mathrm{type}, v_\mathrm{route} \right]^\intercal,
\end{equation}
consisting of the vector's start and end point, a one-hot encoding for the polyline type and a discrete value indicating if the corresponding polyline belongs to the route the agent should follow.

To obtain polyline embeddings, vector nodes belonging to the same polyline are connected in a fully connected graph and passed to the subgraph network presented in \cite{Gao20}. In the subgraph network, first multiple subgraph layers are applied each updating the node features according to
\begin{equation}
    \mathbf{v}_i \leftarrow f_\mathrm{rel} \left(g_\mathrm{enc} \left(  \mathbf{v}_i \right), f_\mathrm{agg} \left( \{g_\mathrm{enc} \left( \mathbf{v}_j \right)\} \right)  \right),
\end{equation}
where the function $g_\mathrm{enc}$ updates the individual node features, $f_\mathrm{agg}$ aggregates information from all neighboring nodes and $f_\mathrm{rel}$ relates the individual and the aggregated node features. In a second step the polyline embeddings are obtained via
\begin{equation}
    \mathbf{q} = f_\mathrm{agg} \left( \{ \mathbf{v}_i \} \right).
\end{equation}
Note that although the number $L$ of vectors per polyline varies depending on the total length of the polyline, the length of the resulting polyline embedding $\mathbf{q}$ remains constant. We used a \gls{mlp} for $g_\mathrm{enc}(\cdot)$, an element-wise max-pooling operation for $f_\mathrm{agg}(\cdot)$ and a concatenation for $f_\mathrm{rel}(\cdot)$.

\ifnewmodelversion
\emph{Agent Encoder}:
\fi
In \cite{Gao20}, the agents are also approximated as a sequence of vectors formed by their last positions. However, this approximation implicitly includes the last executed actions, which might lead to the model assigning high importance to this feature and ignoring other relevant information \cite{Lenz17}. Because of this, we decided to approximate the agents using a simple feature vector that describes only the agent's current state
\begin{equation}
    \mathbf{x}_\mathrm{agent} = \left[ x_\mathrm{vel}, \mathbf{x}_\mathrm{size}, \mathbf{x}_\mathrm{pos}, x_\mathrm{head} \right]^\intercal,
\end{equation}
consisting of its velocity, size (width and length), position and heading. To obtain agent embeddings, we use a simple \gls{mlp} to process the agent feature vectors $\mathbf{z} = \mathrm{MLP} \left( \mathbf{x}_\mathrm{agent} \right)$. Note that both the ego agent, as well as the agents observed by the ego, are encoded this way.

\emph{Interaction Model}:
\ifnewmodelversion
To model the map-dependent social interactions, we combine the polyline embeddings $\mathbf{q}$ and agent embeddings $\mathbf{z}$ to $\mathbf{P}_\mathrm{local} = \left(\mathbf{q}, \mathbf{z} \right)$ and apply a projected cross-attention operation \cite{Vaswani17} that refines the ego embedding
\begin{equation}
    \mathbf{p}_\mathrm{ego}^\mathrm{global} = \mathrm{softmax} \left( \mathbf{p}_\mathrm{ego}^Q \mathbf{P}_K^\intercal \right) \mathbf{P}_V,
\end{equation}
where $\mathbf{P}_Q$, $\mathbf{P}_K$, and $\mathbf{P}_V$ are separate linear projections of $\mathbf{P}_\mathrm{local}$, and $\mathbf{p}_\mathrm{ego}^Q$ is the ego row of $\mathbf{P}_Q$.
\fi

\emph{Decoder}:
The decoder maps the interaction- and map-aware embedding of the ego to the actions it should execute in the environment. The decoder is modeled as an \gls{mlp} that emits the mean of an action distribution, in our case a 2D Gaussian distribution, while the corresponding diagonal covariance matrix is a trainable vector that is independent from the input observation. As proposed in \cite{Haarnoja18}, we bound the actions by applying a $\tanh$ function after sampling from the Gaussian distribution, and scale the actions to their corresponding range discussed in paragraph \ref{subsec:action_space} during execution. As for \gls{bc} no sampling from an action distribution is required, the $\tanh$ function is directly applied to the calculated mean.

\subsubsection{Value Function Estimator}
For the value function estimator, we employed a similar model as for the policy, differing only in the decoder used. Since only a single numerical value should be estimated, we modeled the decoder as an \gls{mlp} that takes the interaction- and map-aware embedding of the ego as input and directly emits the value estimate.

\subsection{Reward Function}
We manually define a reward function as a sum of different reward terms
\begin{equation} \label{eq:reward}
    r = r_\mathrm{vel} + r_\mathrm{offtr} + r_\mathrm{crash} + r_\mathrm{a_\mathrm{lon}} + r_\mathrm{a_\mathrm{lat}},
\end{equation}
which is similar to the reward function used in \cite{Sackmann22}. The first three terms,
\begin{align}
    r_\mathrm{vel} &= 1 - \abs{v - v_\mathrm{target}} / v_\mathrm{target} & &\text{clipped to} \left[0, 1\right], \\
    r_\mathrm{offtr} &= -10  & &\text{if ego is off track}, \\
    r_\mathrm{crash} &= -5 - 1.5 v  & &\text{if ego crashed}
\end{align}
describe the general driving task: Drive with a defined target speed $v_\mathrm{target}$, while at the same time leaving the track and collisions with other vehicles should be prevented. The two following terms
\begin{align}
    r_\mathrm{a_\mathrm{lon}} &= -\left( a_\mathrm{lon} / a_\mathrm{max} \right)^2  & &\text{clipped to} \left[-1, 0\right],  \\
    r_\mathrm{a_\mathrm{lat}} &= -\left( a_\mathrm{lat} / a_\mathrm{max} \right)^2  & &\text{clipped to} \left[-1, 0\right]
\end{align}
are intended to increase the driver's comfort by penalizing large accelerations. In our experiments, the two parameters $ v_\mathrm{target}$ and $a_\mathrm{max}$ are set to $\SI{9}{\meter\per\second}$ and $\SI{5}{\meter\per\second^2}$, respectively.

\section{EXPERIMENTS}
\begin{figure*}[!t]
      \centering
      {
      \setlength{\fboxrule}{0pt}
      \framebox{\includegraphics[width=0.887\textwidth]{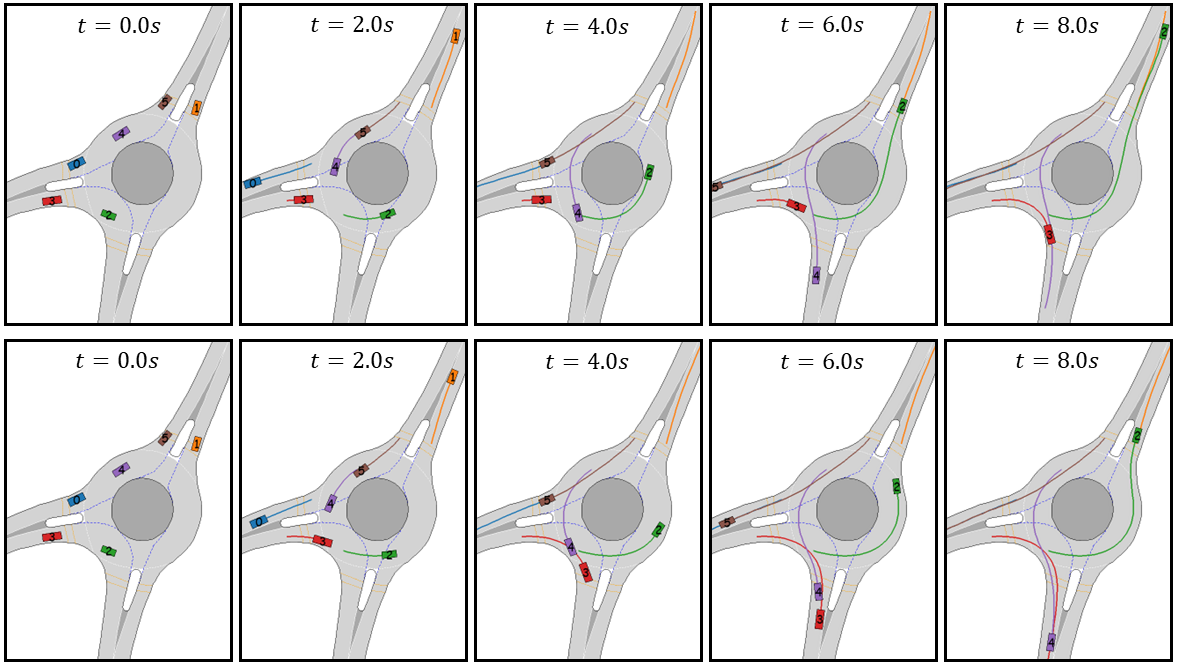}}
      }
      \caption{Temporal snapshots of the same test episode resulting from executing the \gls{bc} model (top) and the $\textit{MARL}_{1\times10^{-5}}$ \gls{marl} model (bottom). Each vehicle is  controlled by a copy of the same shared policy.
      Both models are capable of maneuvering through the roundabout.
      Still, the \gls{bc} model tends to gradually approach either side of the road, while the MARL model remains within the track but exhibits more reckless behavior, \eg, it aggressively merges into the roundabout and tailgates its preceding vehicles.
      Please note that the map has been cropped in these images to improve visualization.}
      \label{fig:snapshots}
\end{figure*}

\subsection{Setup}
\emph{Dataset}:
In general, \gls{rl} does not require a dataset. However, to train our model under realistic conditions, we use a dataset recorded in real traffic to initialize the traffic situations. The same data is used for training the \gls{bc} model. We employ the publicly available INTERACTION dataset \cite{Zhan19} for our experiments. Specifically, we look at the \textit{DR\_DEU\_Roundabout\_OF} scene, which includes a static map, captured using a drone, and 12 recordings comprised to a total recording time of 55 minutes. In total, 1083 vehicles were recorded. We use ten recordings for training the model and the remaining two for validation and final testing, respectively. Modeling also the behavior of vulnerable road users, \ie, pedestrians or bicycles, is beyond the scope of this work, hence, here the corresponding tracks are omitted. Furthermore, we filtered out the last second of individual vehicles that are already in a termination state, \ie, left the track, which in our case might result from unintended behavior, \ie, vehicles parking next to the road. The target actions used for training the \gls{bc} model were calculated by applying the inverse of the bicycle model according to equation (3) and (4) in \cite{Schulz19}.

\emph{Simulation}:
Real situations from the dataset are used to initialize the simulated traffic situations. The initialized traffic situations are then simulated by iteratively executing the model for each vehicle in the scene. If an agent leaves its track or collides with another vehicle, the corresponding vehicle is removed from the situation and the simulation is continued with the remaining vehicles. The initialized situations are simulated for $100$ steps during training and $200$ steps during evaluation, with $\Delta t=0.2s$ being the duration between two consecutive simulation steps. When a vehicle has not reached the end of the road during that time, a timeout is declared.

\subsection{Training Details}
The \gls{mlp}s used employ a single hidden layer followed by a linear output layer. The hidden layer includes a linear layer with $64$ units, layer normalization \cite{Ba16}, and the ReLU activation function.
\ifnewmodelversion
The map encoder employs three subgraph layers.
\fi
For the \gls{mlp}s used for $g_\mathrm{enc}(\cdot)$, the output dimension is set to its input dimension. Additionally, three separate linear layers, each with 64 units, are used for the linear projections of $P_\mathrm{local}$. To accelerate the training process, we initialize the decoder of the model to produce action distributions centered around $(0, 0)$, as proposed in \cite{Andrychowicz20}.

The \gls{bc} model is trained for $300$ epochs with a minibatch size of $1024$ and a learning rate of $5\times10^{-5}$. Since for \gls{rl} good actions must be discovered through trial-and-error, a larger number of training epochs is needed. Hence, for \gls{rl}, training is performed for $10.000$ epochs. In each epoch a new set of experiences is collected by simulating $50$ traffic situations simultaneously. The model is trained with the Adam optimizer \cite{Kingma14} and a learning rate of $2\times10^{-4}$, whereas the learnable vector for the covariance matrix is trained with a separate optimizer. While increased randomness in the actions promotes exploration and thus helps the agent to make informed decisions, it might prevent the agent from exploiting the known optimal decisions during training. Hence, to investigate the influence of the learnable covariance, we train two different \gls{rl} models, one with a learning rate of $5\times10^{-5}$ and the second with a learning rate of $1\times10^{-5}$ for the separate covariance optimizer, denoted as $\textit{MARL}_{5\times10^{-5}}$ and $\textit{MARL}_{1\times10^{-5}}$, respectively. Following the recommendations of \cite{Andrychowicz20}, we use advantage and observation normalization, and perform training by using minibatches and going over the full data multiple times. In our case, the size of the minibatches is $1024$ and we iterate twice over the collected data per epoch. The discount factor is set to $\gamma = 0.99$, the \gls{ppo}-clipping parameter to $\epsilon = 0.2$, and for the \gls{gae} $\lambda = 0.9$ is used.

\subsection{Qualitative Results}
In this section, we qualitatively compare the learned behavior of a \gls{bc} model with that of a \gls{rl} model. Since both \gls{rl} models learned a similar behavior, only the $\textit{MARL}_{1\times10^{-5}}$ model is used for this comparison.
Figure \ref{fig:snapshots} shows temporal snapshots of the learned behavior.

The \gls{bc} model has learned to handle right-of-way situations and follows the roundabout relatively well. However, issues arise as many vehicles gradually approach either side of the road. This issue becomes even more apparent upon exiting the roundabout. In some additional situations, we observed vehicles attempting to correct this behavior by steering in the opposite direction. However, this often results in overshooting and inadvertently driving of the road or into oncoming traffic.

This observed behavior exhibited by the \gls{bc} model can be attributed to the aforementioned covariate shift. During the first couple of simulation steps, the observations encountered by the agent resemble those used for training. However, minor errors in the model's behavior lead to slight deviations from expert driving. These small deviations accumulate, as the rollout is performed by recursively executing the learned policy. Consequently, the agent might end up in situations that differ significantly from the situations included in the training dataset. When faced with such situations, the actions chosen by the policy become unpredictable and, as a result, lead to suboptimal or unsafe behavior. This phenomenon affects the model's performance even more after the agent has left the roundabout. Since in the dataset the recording of an agent ends shortly after leaving the roundabout, such situations are strongly underrepresented in the training data. The learned model struggles to extrapolate its learned behavior to such situations, leading to the observed unsafe behavior.

\begin{table}[t]
\centering
\caption{Quantitative Model Performance}
\label{tab:quantitative}
\begin{tabular}{|c|c c c|}
\hline
\textbf{Model} & \textbf{Collision [\%]} & \textbf{Off-Track [\%]} & \textbf{Timeout [\%]} \\ \hline
\textbf{$\textit{BC}$}            & $2.022$     & $87.291$     & $0.289$     \\
\textbf{$\textit{MARL}_{5\times10^{-5}}$}     & $0.982$     & $0.347$     & $\mathbf{0.0}$     \\
\textbf{$\textit{MARL}_{1\times10^{-5}}$}     & $\mathbf{0.347}$     & $\mathbf{0.231}$     & $\mathbf{0.0}$     \\ \hline
\end{tabular}
\end{table}

On the other hand, the \gls{rl} model has learned to safely maneuver through the roundabout. This includes handling right-of-way situations, exiting the roundabout at the correct exit, and following the road until the end of the road is reached. Compared to the \gls{bc} model, when driving in the roundabout, the \gls{rl} model orients itself more to the outer edge of the road. However, it can be seen that the \gls{rl} model drives less carefully than the \gls{bc} model, \ie, it, when possible, aggressively enters the roundabout and tailgates its preceding vehicles. Furthermore, the model often drives closer to the edge of the road.

The different behavior can be explained by both learning in a simulated environment and the reward function defined in (\ref{eq:reward}). First, by learning in a simulated environment, the model is able to learn a behavior that in every encountered situation is optimal \wrt to the defined reward function without relying on expert demonstrations. The reward function, as expressed in (\ref{eq:reward}), penalizes leaving the road and excessive accelerations. Consequently, the model learns to navigate along the road while maintaining low accelerations. While the latter leads to smooth driving, it also enforces driving close to the outer edge of the roundabout, as this reduces the curvature and hence the lateral acceleration acting on the driver.

However, the reward function also leads to reckless behavior. In (\ref{eq:reward}) neither cooperation is rewarded, nor tailgating or driving close to the road boundary is penalized. Because of the agent not being rewarded for cooperation, \eg, giving way at the yield line, aggressively merging into the roundabout yields higher rewards than stopping at the yield line and giving way. Still, in situations where merging into the roundabout would lead to a collision, stopping at the yield line results in higher long-term rewards. Additionally, because tailgating and driving close to the road boundary is not penalized, the model does not learn to prevent such situations, leading to more or less critical behavior. While this critical behavior yields the highest returns in the simulated environment, it might lead to collisions when the other traffic participants act differently than expected.

\subsection{Quantitative Results}
Since the simulation of a single traffic situation does not allow to draw conclusions on the overall model performance, we also compare both approaches quantitatively by initializing and simulating $200$ randomly sampled situations from the test dataset. The initialized situations contain a total of $577$ agents. Specifically, in these situations, we investigate the number of vehicles causing a collision, leaving the track and experiencing a timeout. The measured results are shown in Table \ref{tab:quantitative}, where each cell is the mean of three models trained with different random seeds for the initial model weights.

Comparing the results, the \gls{bc} model performs worst \wrt all metrics. The vast majority of the vehicles controlled by the \gls{bc} model end up leaving the track at some point during simulation. Notably, the number of collisions is significantly lower than the number of vehicles leaving the track. This observation can be explained by the fact that the most interactive situation, merging into the roundabout, is already encountered at relatively early stages of the simulation, where model errors have not yet accumulated to such an extent. Furthermore, this relatively low collision rate also indicates that the model effectively learns to avoid rear-end collisions. Still, some agents fail to reach the end of the road, despite not leaving the track or causing any collisions, thus experiencing a timeout.

Both \gls{rl} models achieve a significant reduction in the number of collisions, vehicles leaving the track and timeouts. Notably, the latter even reduced to $0.0 \%$ for both models. Training the model with the smaller learning rate for the separate covariance optimizer further reduced the number of caused collisions from $\SI{0.982}{\%}$ to $\SI{0.347}{\%}$ and the number of vehicles leaving the track from $\SI{0.347}{\%}$ to $\SI{0.231}{\%}$. As a consequence of the reduced learning rate, the action variance decreases more slowly. Hence, the model acts more randomly during early training, experiencing a larger variety of situations, which is beneficial for the resulting behavior. Additionally, given that other vehicles also act more randomly during training, it becomes crucial for the policy interacting with them to handle such unexpected behavior, resulting in a more robust policy.

\section{CONCLUSION}
This work focuses on modeling driving behavior in interactive driving situations. The task is formulated as a \gls{pomg} and solved by combining graph-based representations of the agent's local environment and \gls{marl}. Assuming homogeneity among the agents enables us to train the model using the on-policy \gls{ppo} algorithm, which accounts well for the non-stationarity arising from multiple agents concurrently learning in a shared environment. Our approach incorporates a vectorized representation of an agent's static environment and introduces an adapted version of VectorNet \cite{Gao20} to map these local observations to actions. By utilizing this framework, our model has the potential to handle diverse situations without requiring manual feature engineering. We evaluate the proposed model in a roundabout scenario initialized with real traffic situations and compare it to a model learned via \gls{bc}. The models are first compared qualitatively by inspecting their learned driving characteristics and then quantitatively by measuring their performance on a diverse set of traffic situations. Both models learn to drive through the roundabout, indicating that the vectorized representation of the environment in combination with the proposed graph network is well suited for modeling and understanding complex road layouts and interactions between agents. Still, the results show that, other than the \gls{bc} model, the \gls{marl} model is able to better anticipate the consequences of its actions, thus not suffering from an accumulation of errors.

Manually defining a reward function that leads to policies exhibiting realistic behavior is a tedious task. Hence, future work could employ inverse reinforcement learning methods for learning the reward function from expert demonstration, alleviating the burden of manual specification.

Additionally, our assumption of agent homogeneity represents a simplified problem formulation. Considering that real-world drivers exhibit individual driving styles, there exists a need to account for the heterogeneity among traffic participants. To address this, our future research will explore approaches that accommodate and model the diverse behaviors exhibited by real drivers.

\bibliographystyle{IEEEtran}
\bibliography{library.bib}

@inproceedings{Gao20,
  title={Vectornet: Encoding hd maps and agent dynamics from vectorized representation},
  author={Gao, Jiyang and Sun, Chen and Zhao, Hang and Shen, Yi and Anguelov, Dragomir and Li, Congcong and Schmid, Cordelia},
  booktitle={Proceedings of the IEEE/CVF Conference on Computer Vision and Pattern Recognition},
  pages={11525--11533},
  year={2020}
}

@inproceedings{Konstantinidis21,
  title={Parameter Sharing Reinforcement Learning for Modeling Multi-Agent Driving Behavior in Roundabout Scenarios},
  author={Konstantinidis, Fabian and Sackmann, Moritz and De Candido, Oliver and Hofmann, Ulrich and Thielecke, J{\"o}rn and Utschick, Wolfgang},
  booktitle={2021 IEEE International Intelligent Transportation Systems Conference (ITSC)},
  pages={1974--1981},
  year={2021},
  organization={IEEE}
}

@inproceedings{Gupta17,
  title={Cooperative Multi-Agent Control Using Deep Reinforcement Learning},
  author={Gupta, Jayesh K and Egorov, Maxim and Kochenderfer, Mykel},
  booktitle={International Conference on Autonomous Agents and Multiagent Systems},
  pages={66--83},
  year={2017},
  organization={Springer}
}

@article{Witt20,
  title={Is independent learning all you need in the starcraft multi-agent challenge?},
  author={de Witt, Christian Schroeder and Gupta, Tarun and Makoviichuk, Denys and Makoviychuk, Viktor and Torr, Philip HS and Sun, Mingfei and Whiteson, Shimon},
  journal={arXiv preprint arXiv:2011.09533},
  year={2020}
}

@article{Lowe17,
  title={Multi-Agent Actor-Critic for Mixed Cooperative-Competitive Environments},
  author={Lowe, Ryan and Wu, Yi and Tamar, Aviv and Harb, Jean and Abbeel, Pieter and Mordatch, Igor},
  journal={arXiv preprint arXiv:1706.02275},
  year={2017}
}

@article{Schulman15GAE,
  title={High-dimensional continuous control using generalized advantage estimation},
  author={Schulman, John and Moritz, Philipp and Levine, Sergey and Jordan, Michael and Abbeel, Pieter},
  journal={arXiv preprint arXiv:1506.02438},
  year={2015}
}

@article{Schulman17,
  title={Proximal policy optimization algorithms},
  author={Schulman, John and Wolski, Filip and Dhariwal, Prafulla and Radford, Alec and Klimov, Oleg},
  journal={arXiv preprint arXiv:1707.06347},
  year={2017}
}

@book{Sutton18,
  title={Reinforcement learning: An introduction},
  author={Sutton, Richard S and Barto, Andrew G},
  year={2018},
  publisher={MIT press}
}

@inproceedings{Lenz17,
  title={Deep neural networks for Markovian interactive scene prediction in highway scenarios},
  author={Lenz, David and Diehl, Frederik and Le, Michael Truong and Knoll, Alois},
  booktitle={2017 IEEE Intelligent Vehicles Symposium (IV)},
  pages={685--692},
  year={2017},
  organization={IEEE}
}

@article{Zhan19,
  title={Interaction dataset: An international, adversarial and cooperative motion dataset in interactive driving scenarios with semantic maps},
  author={Zhan, Wei and Sun, Liting and Wang, Di and Shi, Haojie and Clausse, Aubrey and Naumann, Maximilian and Kummerle, Julius and Konigshof, Hendrik and Stiller, Christoph and de La Fortelle, Arnaud and others},
  journal={arXiv preprint arXiv:1910.03088},
  year={2019}
}

@article{Kingma14,
  title={Adam: A method for stochastic optimization},
  author={Kingma, Diederik P and Ba, Jimmy},
  journal={arXiv preprint arXiv:1412.6980},
  year={2014}
}

@article{Andrychowicz20,
  title={What matters in on-policy reinforcement learning? a large-scale empirical study},
  author={Andrychowicz, Marcin and Raichuk, Anton and Sta{\'n}czyk, Piotr and Orsini, Manu and Girgin, Sertan and Marinier, Raphael and Hussenot, L{\'e}onard and Geist, Matthieu and Pietquin, Olivier and Michalski, Marcin and others},
  journal={arXiv preprint arXiv:2006.05990},
  year={2020}
}

@inproceedings{Liang20,
  title={Learning lane graph representations for motion forecasting},
  author={Liang, Ming and Yang, Bin and Hu, Rui and Chen, Yun and Liao, Renjie and Feng, Song and Urtasun, Raquel},
  booktitle={Computer Vision--ECCV 2020: 16th European Conference, Glasgow, UK, August 23--28, 2020, Proceedings, Part II 16},
  pages={541--556},
  year={2020},
  organization={Springer}
}

@inproceedings{Sackmann22,
  title={Learning a Diverse and Cooperative Policy for Predicting Roundabout Traffic Situations},
  author={Sackmann, Moritz and Bey, Henrik and Hofmann, Ulrich and Thielecke, J{\"o}rn},
  booktitle={14. Workshop Fahrerassistenz und automatisiertes Fahren},
  year={2022}
}

@article{Vaswani17,
  title={Attention is all you need},
  author={Vaswani, Ashish and Shazeer, Noam and Parmar, Niki and Uszkoreit, Jakob and Jones, Llion and Gomez, Aidan N and Kaiser, {\L}ukasz and Polosukhin, Illia},
  journal={Advances in neural information processing systems},
  volume={30},
  year={2017}
}

@inproceedings{Gilles22,
  title={Gohome: Graph-oriented heatmap output for future motion estimation},
  author={Gilles, Thomas and Sabatini, Stefano and Tsishkou, Dzmitry and Stanciulescu, Bogdan and Moutarde, Fabien},
  booktitle={2022 International Conference on Robotics and Automation (ICRA)},
  pages={9107--9114},
  year={2022},
  organization={IEEE}
}

@inproceedings{Poggenhans18,
  title={Lanelet2: A high-definition map framework for the future of automated driving},
  author={Poggenhans, Fabian and Pauls, Jan-Hendrik and Janosovits, Johannes and Orf, Stefan and Naumann, Maximilian and Kuhnt, Florian and Mayr, Matthias},
  booktitle={2018 21st International Conference on Intelligent Transportation Systems (ITSC)},
  pages={1672--1679},
  year={2018},
  organization={IEEE}
}

@inproceedings{Zeng21,
  title={Lanercnn: Distributed representations for graph-centric motion forecasting},
  author={Zeng, Wenyuan and Liang, Ming and Liao, Renjie and Urtasun, Raquel},
  booktitle={2021 IEEE/RSJ International Conference on Intelligent Robots and Systems (IROS)},
  pages={532--539},
  year={2021},
  organization={IEEE}
}

@inproceedings{Schulz19,
  title={Learning interaction-aware probabilistic driver behavior models from urban scenarios},
  author={Schulz, Jens and Hubmann, Constantin and Morin, Nikolai and L{\"o}chner, Julian and Burschka, Darius},
  booktitle={2019 IEEE Intelligent Vehicles Symposium (IV)},
  pages={1326--1333},
  year={2019},
  organization={IEEE}
}

@article{Spencer21,
  title={Feedback in imitation learning: The three regimes of covariate shift},
  author={Spencer, Jonathan and Choudhury, Sanjiban and Venkatraman, Arun and Ziebart, Brian and Bagnell, J Andrew},
  journal={arXiv preprint arXiv:2102.02872},
  year={2021}
}

@inproceedings{Zhao21,
  title={Tnt: Target-driven trajectory prediction},
  author={Zhao, Hang and Gao, Jiyang and Lan, Tian and Sun, Chen and Sapp, Ben and Varadarajan, Balakrishnan and Shen, Yue and Shen, Yi and Chai, Yuning and Schmid, Cordelia and others},
  booktitle={Conference on Robot Learning},
  pages={895--904},
  year={2021},
  organization={PMLR}
}

@inproceedings{Gu21,
  title={Densetnt: End-to-end trajectory prediction from dense goal sets},
  author={Gu, Junru and Sun, Chen and Zhao, Hang},
  booktitle={Proceedings of the IEEE/CVF International Conference on Computer Vision},
  pages={15303--15312},
  year={2021}
}

@inproceedings{Haarnoja18,
  title={Soft Actor-Critic: Off-Policy Maximum Entropy Deep Reinforcement Learning with a Stochastic Actor},
  author={Haarnoja, Tuomas and Zhou, Aurick and Abbeel, Pieter and Levine, Sergey},
  booktitle={International Conference on Machine Learning},
  pages={1861--1870},
  year={2018},
  organization={PMLR}
}

@inproceedings{Carla17,
  title={CARLA: An Open Urban Driving Simulator},
  author={Dosovitskiy, Alexey and Ros, German and Codevilla, Felipe and Lopez, Antonio and Koltun, Vladlen},
  booktitle={Conference on robot learning},
  pages={1--16},
  year={2017},
  organization={PMLR}
}

@article{Hubmann18,
  title={Automated driving in uncertain environments: Planning with interaction and uncertain maneuver prediction},
  author={Hubmann, Constantin and Schulz, Jens and Becker, Marvin and Althoff, Daniel and Stiller, Christoph},
  journal={IEEE Transactions on Intelligent Vehicles},
  volume={3},
  number={1},
  pages={5--17},
  year={2018},
  publisher={IEEE}
}

@article{Ba16,
  title={Layer normalization},
  author={Ba, Jimmy Lei and Kiros, Jamie Ryan and Hinton, Geoffrey E},
  journal={arXiv preprint arXiv:1607.06450},
  year={2016}
}

@inproceedings{Diehl21,
  title={VectorRL: Interpretable Graph-based Reinforcement Learning for Automated Driving},
  author={Diehl, Christopher and Waldeyer, Tamino and Hoffmann, Frank and Bertram, Torsten},
  booktitle={Proceedings 31. Workshop Computational Intelligence},
  volume={25},
  pages={55},
  year={2021}
}

@article{Kesting10,
  title={Enhanced intelligent driver model to access the impact of driving strategies on traffic capacity},
  author={Kesting, Arne and Treiber, Martin and Helbing, Dirk},
  journal={Philosophical Transactions of the Royal Society A: Mathematical, Physical and Engineering Sciences},
  volume={368},
  number={1928},
  pages={4585--4605},
  year={2010},
  publisher={The Royal Society Publishing}
}

@article{Kestin07,
  title={General lane-changing model MOBIL for car-following models},
  author={Kesting, Arne and Treiber, Martin and Helbing, Dirk},
  journal={Transportation Research Record},
  volume={1999},
  number={1},
  pages={86--94},
  year={2007},
  publisher={SAGE Publications Sage CA: Los Angeles, CA}
}

@inproceedings{Bouton20,
  title={Reinforcement learning with iterative reasoning for merging in dense traffic},
  author={Bouton, Maxime and Nakhaei, Alireza and Isele, David and Fujimura, Kikuo and Kochenderfer, Mykel J},
  booktitle={2020 IEEE 23rd International Conference on Intelligent Transportation Systems (ITSC)},
  pages={1--6},
  year={2020},
  organization={IEEE}
}

@inproceedings{Rock22,
  title={Quantifying Realistic Behaviour of Traffic Agents in Urban Driving Simulation Based on Questionnaires},
  author={Rock, Teresa and Bahram, Mohammad and Himmels, Chantal and Marker, Stefanie},
  booktitle={2022 IEEE Intelligent Vehicles Symposium (IV)},
  pages={1675--1682},
  year={2022},
  organization={IEEE}
}

@article{Morton16,
  title={Analysis of recurrent neural networks for probabilistic modeling of driver behavior},
  author={Morton, Jeremy and Wheeler, Tim A and Kochenderfer, Mykel J},
  journal={IEEE Transactions on Intelligent Transportation Systems},
  volume={18},
  number={5},
  pages={1289--1298},
  year={2016},
  publisher={IEEE}
}

@inproceedings{Gilles21,
  title={Home: Heatmap output for future motion estimation},
  author={Gilles, Thomas and Sabatini, Stefano and Tsishkou, Dzmitry and Stanciulescu, Bogdan and Moutarde, Fabien},
  booktitle={2021 IEEE International Intelligent Transportation Systems Conference (ITSC)},
  pages={500--507},
  year={2021},
  organization={IEEE}
}

@inproceedings{Kendall19,
  title={Learning to drive in a day},
  author={Kendall, Alex and Hawke, Jeffrey and Janz, David and Mazur, Przemyslaw and Reda, Daniele and Allen, John-Mark and Lam, Vinh-Dieu and Bewley, Alex and Shah, Amar},
  booktitle={2019 International Conference on Robotics and Automation (ICRA)},
  pages={8248--8254},
  year={2019},
  organization={IEEE}
}

@inproceedings{Kong15,
  title={Kinematic and Dynamic Vehicle Models for Autonomous Driving Control Design},
  author={Kong, Jason and Pfeiffer, Mark and Schildbach, Georg and Borrelli, Francesco},
  booktitle={IEEE Intelligent Vehicles Symposium (IV)},
  pages={1094--1099},
  year={2015},
  organization={IEEE}
}
\end{document}